%% file: main.tex
\documentclass{article}
\usepackage{PRIMEarxiv}
\usepackage{iftex}
\ifPDFTeX
  \usepackage[utf8]{inputenc}
\fi
\usepackage[T1]{fontenc}
\input{math_commands.tex}

\usepackage{amssymb}
\usepackage{graphicx}
\usepackage{xcolor}
\usepackage{caption}
\usepackage{url}
\usepackage{float}
\usepackage{tabularx}
\usepackage{booktabs}
\usepackage{multirow}
\usepackage{pifont}
\usepackage{capt-of}
\usepackage{microtype}
\usepackage{placeins}
\usepackage{needspace}
\usepackage{etoolbox}
\usepackage[numbers,square,sort&compress]{natbib}
\usepackage[hidelinks]{hyperref}
\newcommand{\cmark}{\ding{51}}
\newcommand{\xmark}{\ding{55}}
\DeclareRobustCommand{\krug}{{\fontfamily{pcr}\mdseries\selectfont KRUG}}

\makeatletter
\renewcommand{\@fnsymbol}[1]{%
  \ifcase#1\or\ensuremath{*}\or\mbox{\ding{41}}\else\@ctrerr\fi
}
\patchcmd{\@maketitle}
  {\vskip 0.4in \@minus 0.1in \center{ } \vskip 0.2in}
  {\vskip 0.05in}{}{\PackageError{KRUG}{Title spacing patch failed}{}}
\renewcommand{\@toptitlebar}{%
  \vbox to 0pt{\vss
    \hbox to \linewidth{%
      \includegraphics[width=0.22\linewidth]{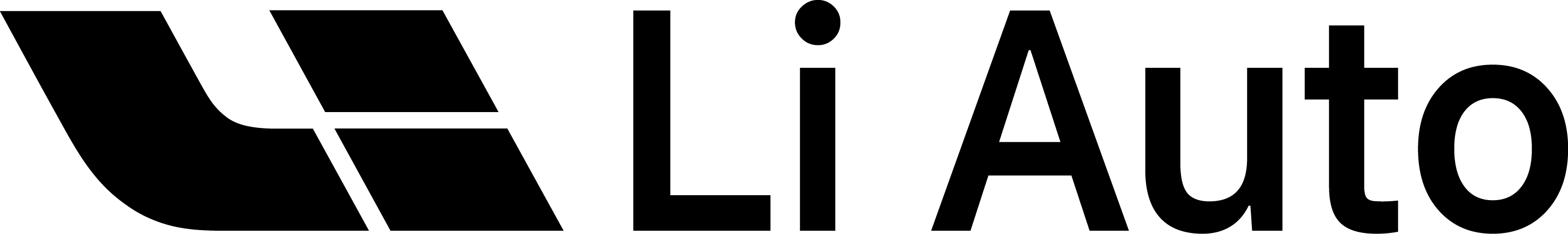}\hspace{15pt}%
      \raisebox{-12.3pt}[0pt][0pt]{\includegraphics[height=40pt]{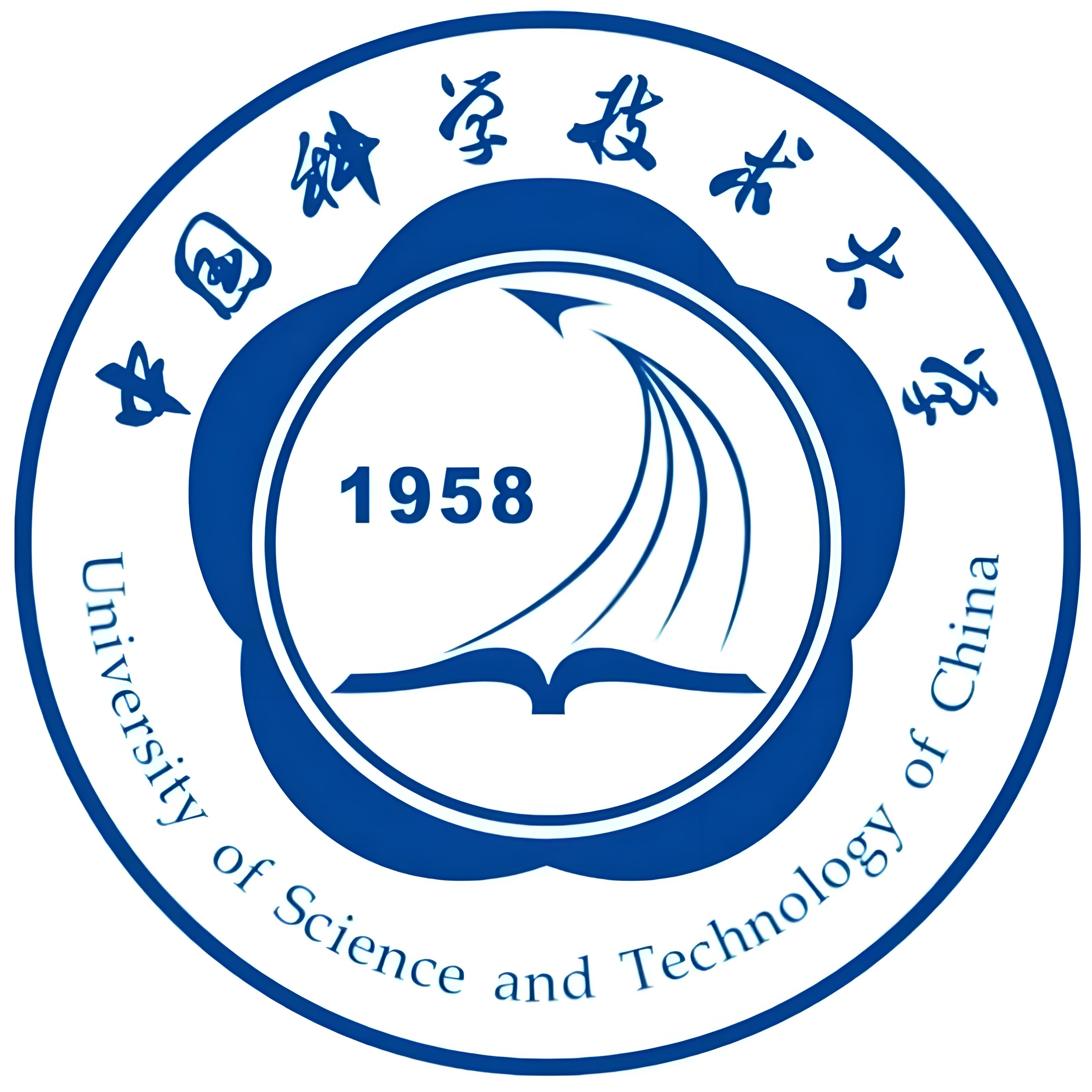}}\hfil\raisebox{-9.3pt}[0pt][0pt]{\includegraphics[height=34pt]{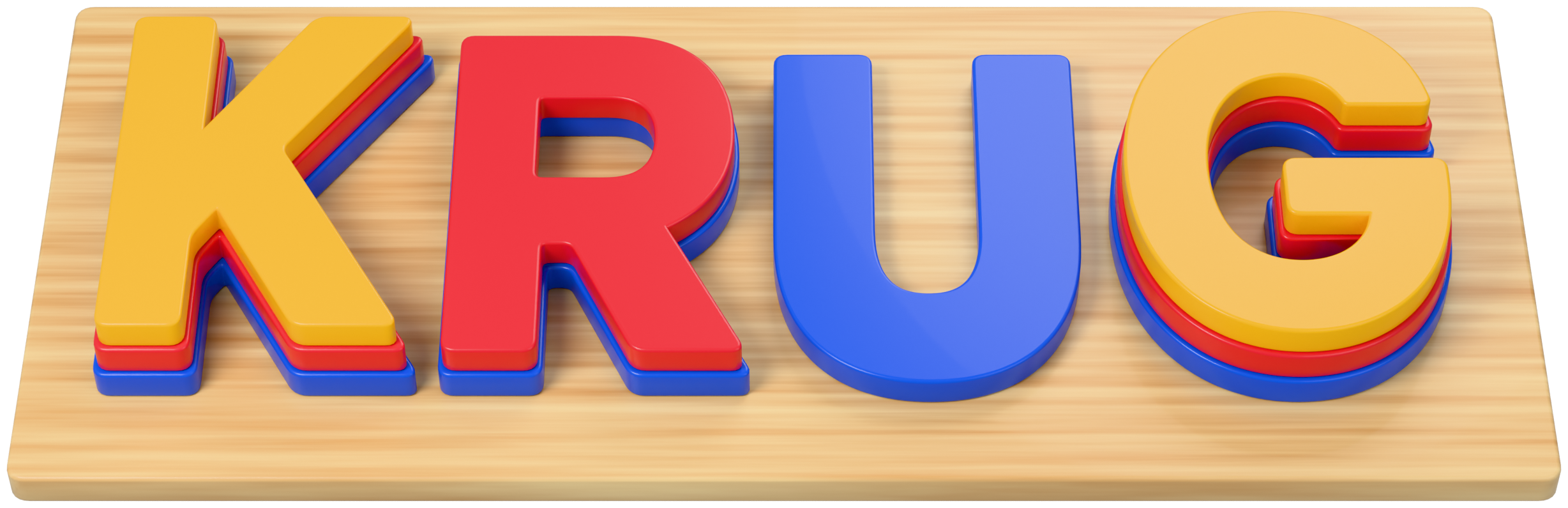}}}%
    \kern 20pt}%
  \hrule height 4.5pt\vskip 6pt}
\renewcommand{\@bottomtitlebar}{%
  \vskip 11.8pt
  {\color[gray]{0.5}\hrule height 2pt}%
  \vskip 0.2pt\nointerlineskip}
\makeatother
\usepackage{tcolorbox}
\definecolor{AbstractFrame}{HTML}{002D28}
\definecolor{AbstractBackground}{HTML}{F0F7F4}
\renewenvironment{abstract}{%
  \begin{tcolorbox}[colback=AbstractBackground,colframe=AbstractFrame,
    boxrule=0.5pt,arc=10pt,boxsep=0pt,
    left=11pt,right=11pt,top=8pt,bottom=8pt,
    before skip=0pt,after skip=0pt]
  \centerline{\large\bfseries\scshape Abstract}\vspace{6pt}%
  \fontsize{10pt}{13.5pt}\selectfont\noindent\ignorespaces
}{%
  \par\end{tcolorbox}%
}

\title{Distilling World Understanding from Video Generators for Robot Control}
\author{%
  \normalfont
  Zhijing Cheng\textsuperscript{1,2}%
\thanks{Equal contribution.}\hspace{0.5em},\hspace{0.6em}%
  Xuancheng Zhang\textsuperscript{2}\footnotemark[1]\hspace{0.5em},\hspace{0.6em}%
  Jizhe Wang\textsuperscript{3},\hspace{0.6em}%
  Qianying Tang\textsuperscript{4},\hspace{0.6em}%
  Xuetao Liu\textsuperscript{5},\hspace{0.6em}%
  Yu Liu\textsuperscript{2},\hspace{0.6em}%
  Xun Yang\textsuperscript{1}\thanks{Corresponding author.} \\[10pt]
  {\normalsize \textsuperscript{1}University of Science and Technology of China
    \quad \textsuperscript{2}Li Auto Inc.
    \quad \textsuperscript{3}Harbin Institute of Technology} \\[3pt]
  {\normalsize \textsuperscript{4}Beijing Jiaotong University
    \quad \textsuperscript{5}Beijing University of Technology} \\[8pt]
  {\small \texttt{mumucc@mail.ustc.edu.cn, xyang21@ustc.edu.cn, zhangxuancheng@lixiang.com}}
}
\date{}

\begin{document}
\raggedbottom
\maketitle
\setcounter{footnote}{0}
\vspace{14pt}
\begin{abstract}
Video generation models have shown promising results in robot control through future scene generation supported by their implicit understanding of the physical world. However, generating realistic textures does not guarantee an accurate representation of physical properties such as depth and motion, which are important for robot control. To leverage Knowledge for Robot control from the implicit Understanding in video Generators, we propose \textsl{\krug{}}, a two-stage framework based on generation as understanding.
To activate this implicit world understanding, we apply multimodal instruction tuning to a pretrained video generator using a small amount of multimodal data, yielding a single World Understanding Expert that generates depth, surface normals, segmentation masks, or optical flow conditioned on modality-specific instructions.
The challenge is to transfer this understanding to a student policy that uses RGB as its only visual input. We introduce World-to-Action Distillation (W2AD), which uses the expert as a frozen teacher and aligns features retrieved from the teacher and student using the same action queries to guide action prediction.
For model training, we construct a multimodal embodied AI dataset by annotating RGB videos from nine sources, with 600,000 training clips and over 1,200 hours counted across available modalities.
\textsl{\krug{}} achieves strong performance on RoboTwin~2.0 and advances the  state of the art on DexJoCo with an average success rate of $60.4\%$.
\par\vspace{0.5em}
\newcommand{\kruglink}[1]{%
  \href{#1}{\textcolor[HTML]{006B4F}{%
    \fontencoding{T1}\fontfamily{lmtt}%
    \bfseries\slshape\selectfont #1}}}
\noindent\textit{\textbf{Project Page:}}\enspace
\kruglink{https://mumucc01.github.io/KRUG}

\noindent\textit{\textbf{Code Repository:}}\enspace
\kruglink{https://github.com/mumucc01/KRUG}
\end{abstract}
\vspace{10pt}

\suppressfloats[t]
\begin{figure}[t]
\captionsetup{font=normalsize}
\centering
\includegraphics[width=0.75\linewidth]{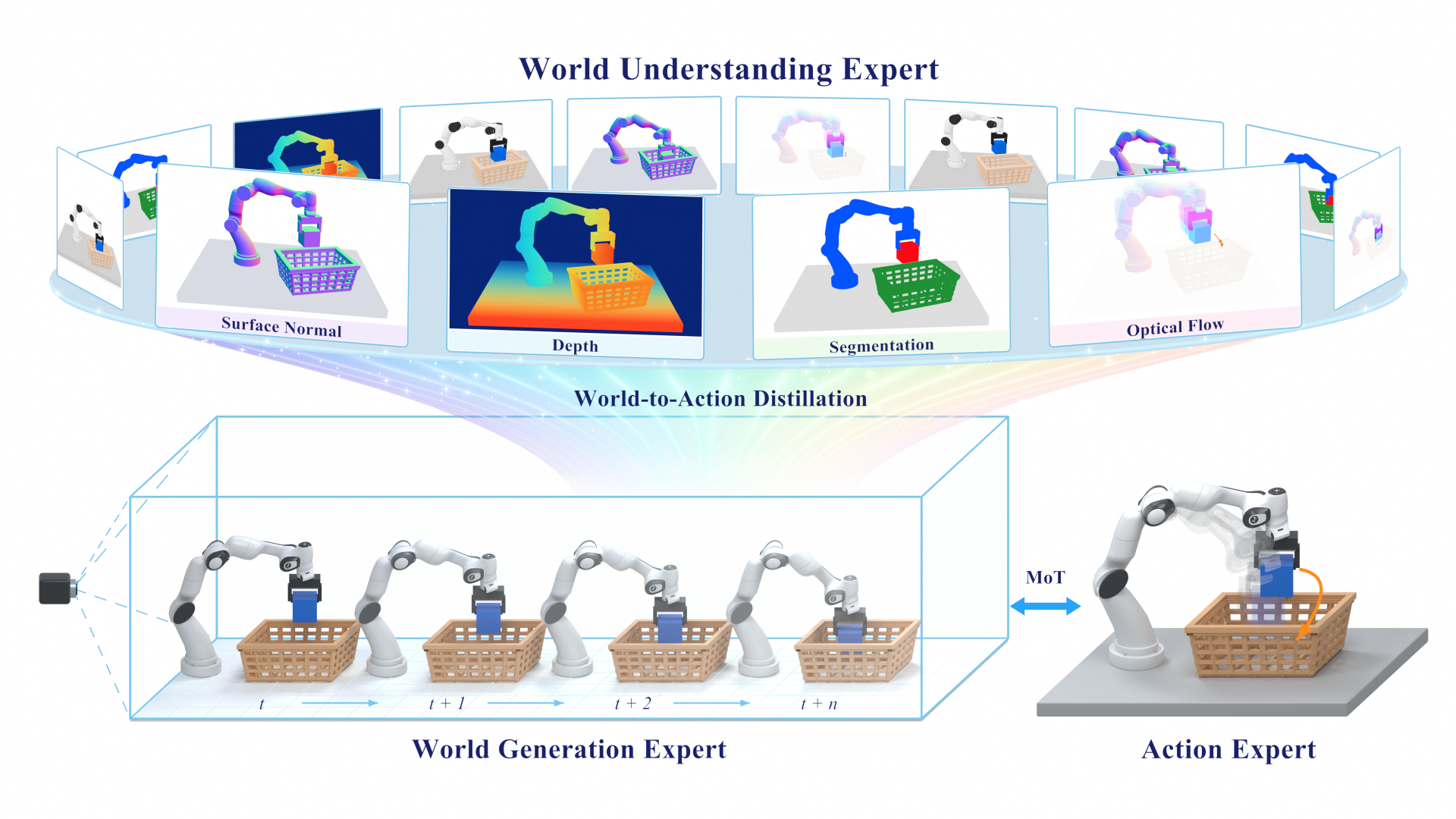}
\caption{\textbf{Distilling multimodal world understanding into action.} \krug{} develops a World Understanding Expert through multimodal instruction tuning, making implicit world knowledge explicit. World-to-Action Distillation transfers this knowledge into a student policy that couples an RGB video generator (World Generation Expert) with an Action Expert through joint attention for action prediction.}
\vspace{-2em}
\label{teaser}
\end{figure}

\flushbottom

\input{sections/1-Introduction}
\input{sections/2-Related-Work}

\input{sections/3-Methods}
\input{sections/4-Experiments}
\newpage
\input{sections/5-Conclusion}

\FloatBarrier
\bibliographystyle{unsrtnat}
\begingroup
\addtolength{\bibsep}{-1.5pt}
\bibliography{references}
\endgroup

\end{document}

%% file: math_commands.tex
\usepackage{amsmath,amsfonts,bm}

\def\eqref#1{equation~\ref{#1}}

\def\1{\bm{1}}

\DeclareMathAlphabet{\mathsfit}{\encodingdefault}{\sfdefault}{m}{sl}
\SetMathAlphabet{\mathsfit}{bold}{\encodingdefault}{\sfdefault}{bx}{n}

%% file: sections/1-Introduction.tex
\section{Introduction}
\vspace{-1.2em}
Robotic manipulation can be formulated as learning a policy that maps visual observations and task instructions to executable actions~\citep{lv2025spatial}. Success depends on how effectively the policy interprets the instruction and understands the physical state of the scene. 
Understanding therefore provides a foundation for linking perception and control~\citep{lv2024robomp,cheng2026mojito}.
Two main design philosophies guide policy learning, one based on understanding current observations and the other on generating future scenes.

Vision-Language-Action (VLA) models such as RT-2~\citep{brohan2023rt}, OpenVLA~\citep{kim2024openvla}, and $\pi_{0}$~\citep{black2024pi_0} build on the visual and language understanding capabilities of pretrained vision-language models. Although these models benefit from broad semantic knowledge, adapting them to robot control still requires massive amounts of paired observation--instruction--action data, which are costly to collect. World Action Models (WAMs) such as VideoVLA~\citep{shen2026videovla}, LingBot-VA~\citep{li2026causal}, and DreamZero~\citep{ye2026world} use video generation to predict future scenes and guide action learning. However, video generative pretraining primarily focuses on visual fidelity rather than world understanding. A generated scene may look realistic yet lack depth awareness or precise object boundaries.
Small pixel shifts in generated videos may have little effect on visual quality but can reduce the accuracy of action prediction.
Recent findings from Vision Banana~\citep{gabeur2026image} and GenCeption~\citep{wang2026video} suggest a way forward by showing that instruction-driven adaptation can elicit world knowledge already encoded in image and video generators.

We propose \krug{} (\textbf{K}nowledge for \textbf{R}obot control from \textbf{U}nderstanding in video \textbf{G}enerators) to turn the implicit world understanding of video generators into direct supervision for robot control.
Building on WAMs, we redefine the video model's role by developing it into an explicit generative world understanding model. 
This raises two challenges. The first is how to extract the physical understanding encoded in a video generator. The second is  to transfer this understanding to an action model to improve action prediction.

As illustrated in Fig.~\ref{teaser}, we first develop a \textbf{World Understanding Expert }through multimodal instruction tuning of a pretrained video generator to activate its implicit world understanding, then transfer its world knowledge to an RGB-based action model through World-to-Action Distillation (W2AD). 
For the first challenge, we start from the information required for robot manipulation. Depth and surface normals support 3D spatial understanding~\citep{zhang2026cortical,xian2026spatialnbv}, while semantic segmentation identifies individual objects. Optical flow provides motion information. Inspired by Vision Banana~\citep{gabeur2026image}, 
we convert these modalities into RGB-style videos with three channels to match the input format of the pretrained video VAE. We then fine-tune the generator with a small amount of multimodal data, allowing it to express its implicit world understanding through multimodal prediction.

For the second challenge, a straightforward approach is to jointly train separate video generators for different modalities with an Action Expert, but this adds parameters. Yet these modalities reflect related physical information. For example, depth and optical flow both reflect a robot arm moving away from a fixed camera. To help the Action Expert capture these relationships, we distill world knowledge from the World Understanding Expert into a student policy through W2AD.

The student consists of a \textbf{World Generation Expert} for future RGB video generation  and an \textbf{Action Expert} for action prediction. 
The teacher receives depth, surface normals, semantic segmentation, and optical flow, while the student takes RGB observations during both training and inference.
Distillation guides the student's representations toward the physical scene structure relevant to action prediction. This allows the student to learn from multimodal world knowledge while retaining its standard RGB-to-action interface.

To implement this design, we fine-tune the pretrained Wan2.2-5B model~\citep{wan2025wan}  in Stage 1 using 600 hours of multimodal data from nine datasets. In Stage 2, the student follows a Mixture-of-Transformers (MoT) architecture, with shared joint attention between the World Generation Expert and the Action Expert. During distillation, we use the same action tokens to query teacher and student features, then align the resulting representations to guide knowledge transfer toward action prediction.

To support training and expand multimodal data resources for embodied AI, we collect data from AgiBot~\citep{bu2025agibot} , CALVIN~\citep{mees2022calvin} , Dex-YCB~\citep{chao2021dexycb} , DexJoCo~\citep{wang2026dexjoco} , DROID~\citep{khazatsky2024droid}, Galaxea~\citep{jiang2025galaxea} , HOI4D~\citep{liu2022hoi4d}, LIBERO~\citep{liu2023libero} , and RoboTwin~\citep{chen2025robotwin}, and generate depth, surface normal, segmentation, and optical flow annotations. The collection covers simulated and real-world robot manipulation and human hand--object interaction. Approximately 140,000 RGB clips yield around 600,000 training clips and over 1,200 hours when counted across available modalities.

Experiments on RoboTwin~\citep{chen2025robotwin} and DexJoCo~\citep{wang2026dexjoco} demonstrate the effectiveness of multimodal supervision for robotic manipulation, with \krug{} setting a new \textbf{state of the art} on DexJoCo. The results further show that our distillation strategy extracts shared features across modalities that support action prediction.

Overall, our contributions can be summarized as follows:

\begin{itemize}

    \item  We propose \krug{}, a framework built on generation as understanding, which develops a pretrained video generator into a World Understanding Expert through instruction tuning with a small amount of multimodal data.

    \item We propose World-to-Action Distillation (W2AD), which uses shared action-token queries to align teacher and student representations, transferring action-relevant multimodal knowledge while preserving RGB-only inference.

    \item We collect a multimodal embodied interaction dataset by collecting data from nine sources and generating multimodal annotations, yielding approximately 600,000 modality-specific training clips totaling over 1,200 hours across modalities.

\end{itemize}

%% file: sections/2-Related-Work.tex
\section{Related Work}
\label{sec:related_work}

\vspace{-0.5em}
\paragraph{Vision--Language--Action Models.}
Vision--Language--Action (VLA) models adapt pretrained vision--language representations for robot control. RT-2~\citep{brohan2023rt} represents actions as text tokens to transfer web-scale knowledge, while OpenVLA~\citep{kim2024openvla} provides an open model trained on diverse robot demonstrations. $\pi_{0.5}$~\citep{pi05}  uses flow matching for continuous action chunks and co-training on heterogeneous data for open-world generalization. These models connect semantic understanding with action prediction without explicitly predicting future scene geometry and motion. Our work complements this approach by making such world knowledge explicit and transferring it into action learning.

\paragraph{World Action Models.}
World action models jointly learn future visual dynamics and robot actions. WorldVLA~\citep{cen2025worldvla} unifies image and action generation within an autoregressive framework. LingBot-VA~\citep{li2026causal} couples future-frame prediction and action generation through an autoregressive diffusion model with a Mixture-of-Transformers architecture. Motus~\citep{bi2026motus} and InternVLA-A1~\citep{cai2026internvla} integrate experts for understanding, visual generation, and action. F1~\citep{lv2025f1} uses visual foresight to guide actions. Future RGB prediction provides temporal supervision, but does not explicitly express physical quantities or semantic labels. Geometric information plays an important role in stereo matching~\citep{Wang_2025_ICCV,wang2025adstereo}, 3D scene generation~\citep{wang2027trifold}, and spatial reasoning in egocentric videos~\citep{pmlr-v306-wang26je}. In camera-controlled video generation, MoCa~\citep{cheng2026moca} disentangles object motion from camera motion to preserve object consistency across frames. For robot manipulation, ME-Dex~1.0~\citep{zhang2026me} jointly predicts future visual observations, tactile signals, and actions. Building on these models, we train a shared video generator to express world understanding through multimodal predictions and distill this knowledge into an RGB-based action policy. 

\paragraph{Knowledge Distillation.}
Cross-modal distillation~\citep{gupta2016cross} transfers supervision between paired modalities by aligning intermediate representations. TRACE-GS~\citep{jiang2026trace} uses privileged geometry to distill trajectories. In embodied control, Learning by Cheating~\citep{chen2020learning} distills a privileged teacher into a camera-based driving policy, while RialTo~\citep{torne2024reconciling} distills a privileged state-based policy into a deployable point-cloud policy. Our W2AD transfers multimodal world understanding into an RGB-based action policy. Shared action queries retrieve task-relevant features from a frozen multimodal teacher and an RGB student, and aligning these features provides supervision tailored to action prediction.

%% file: sections/3-Methods.tex
\section{Method}

\label{sec:method}

\subsection{Problem Formulation and Framework Overview}
\label{sec:method_overview}

At time $t$, the action policy receives RGB observations $\mathcal{O}_t=\{\mathbf{o}_t^v\}_{v=1}^{V}$ from $V$ camera views, the robot state $\mathbf{s}_t$, and a language instruction $c$. It predicts an action chunk of length $H_a$ as
\begin{equation}
\widehat{\mathbf{a}}_{t+1:t+H_a}
=
\pi_{\Theta}
\left(
\mathcal{O}_t,\mathbf{s}_t,c
\right),
\label{eq:policy_mapping}
\end{equation}
where $\Theta$ denotes the policy parameters.

\begin{figure}[t]

\centering

\includegraphics[width=\linewidth]{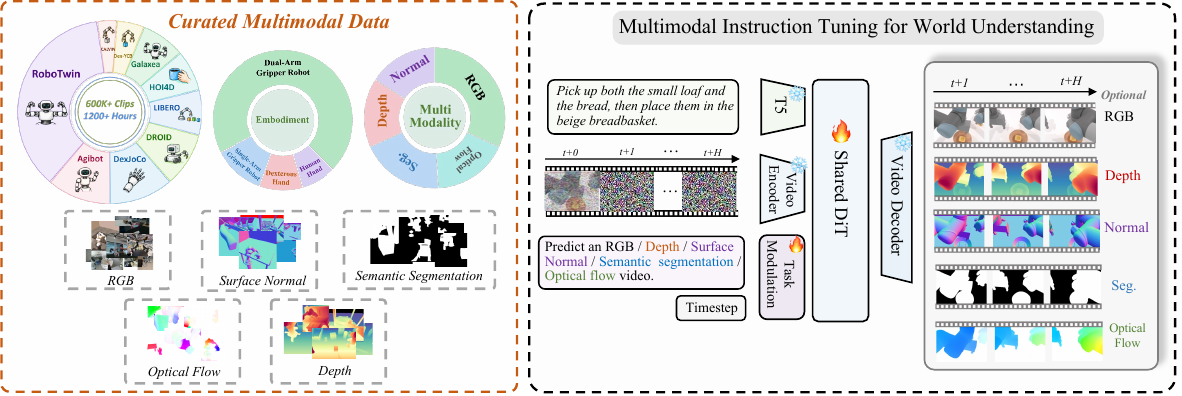}

\caption{\textbf{Multimodal Instruction Tuning for World Understanding.} We curate multimodal manipulation data and train a shared video generator to express its implicit world knowledge through multimodal predictions.}
\vspace{-1em}
\label{pipe_up}
\end{figure}

\begin{figure}[t]

\centering

\includegraphics[width=\linewidth]{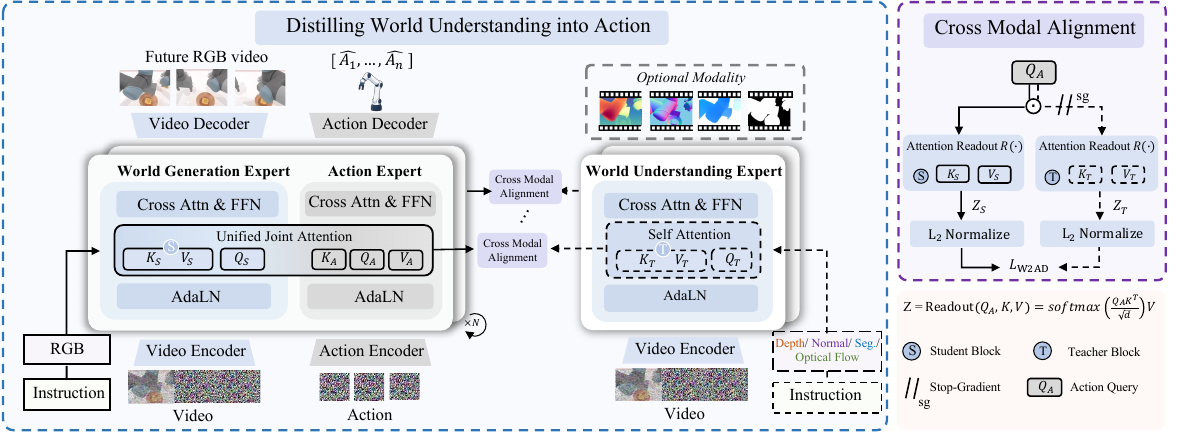}

\caption{\textbf{Distilling World Understanding into Action.} Action queries guide feature alignment between the frozen multimodal teacher and RGB student, transferring world understanding into the action policy.}
\vspace{-1.2em}
\label{pipe_below}
\end{figure}

As shown in Fig.~\ref{pipe_up} and Fig.~\ref{pipe_below}, \krug{} learns this policy in two stages. Stage~1 adapts a pretrained video generator into a \textbf{World Understanding Expert} $\mathcal{U}_{\Phi}$ through multimodal instruction tuning. Conditioned on the current RGB frame, the  instruction $c$, and target modality ID, it predicts future RGB, depth, surface normal, segmentation, or optical flow clips.
Stage~2 introduces World-to-Action Distillation (W2AD). We first tune an Action Expert $\mathcal{A}_{\Omega}$ to attend to relevant features in the World Understanding Expert,  then distill the retrieved information into an RGB-based student policy.

\subsection{Stage 1. Multimodal Instruction Tuning for World Understanding}
\label{sec:stage1}

Stage~1 aims to activate the implicit world understanding of a pretrained video generator through multimodal instruction tuning with a small amount of multimodal data. World understanding includes estimating physical distances, identifying objects, and predicting their future motion. Video generators implicitly capture this  knowledge to produce coherent videos, but their RGB outputs do not explicitly express physical quantities. We make this understanding explicit through multimodal predictions, such as depth for physical distances, segmentation for object regions, and optical flow for motion. Our design converts these targets into RGB-style representations and learns their generation within a single model through unified task modulation.

To support multimodal instruction tuning, we construct a multimodal dataset by collecting existing human and robot manipulation videos and generating multimodal annotations. 
The collection comprises approximately $1{,}200$ hours and $600{,}000$ video clips. For Stage~1 instruction tuning, we use a subset of this collection totaling approximately $600$ hours across modalities. This subset consists primarily of RGB videos, supplemented with a small proportion of clips from auxiliary modalities.
  Examples are shown in Fig.~\ref{pipe_up}.

\paragraph{Multimodal RGB-style Conversion.}
We use Wan2.2-TI2V-5B~~\citep{wan2025wan} as our pretrained video  backbone. Its video VAE processes RGB videos, whereas depth, surface normals, segmentation, and optical flow represent quantities with different numerical ranges and meanings. We convert each  target modality into a three-channel RGB-style video. Let $\mathcal{M}=\{\mathrm{rgb},\mathrm{depth},\mathrm{normal},
\mathrm{seg},\mathrm{flow}\}$ denote the set of target modalities. For each $m\in\mathcal{M}$, a reversible mapping $R_m$ converts the target clip $\mathbf{y}^{m}$ into an RGB-style clip $\mathbf{x}^{m}=R_m(\mathbf{y}^{m})$. The inverse mapping recovers the corresponding physical quantities or labels.

\suppressfloats[t] %

\vspace{-0.5em}
\paragraph{Model Architecture and Training Strategy.}
As illustrated in Fig.~\ref{pipe_up}, we train a single Wan model to predict RGB-style clips across all modalities. 
Training separate generators may lead to inconsistent representations of these shared properties, whereas a shared model encourages consistent scene representations across modalities.

We process each camera view independently and sample a target modality $m$.  The video VAE encodes the current RGB frame and the converted future clip of the target modality $m$.   The current-frame latent remains clean, while the future latents are perturbed with Gaussian noise at timestep $\tau$. 
A  T5  text encoder maps instruction $c$ to $e_c$, and Unified Task Modulation combines $m$ and $\tau$ into $e_{\tau,m}$. These conditions  guide the shared DiT, which processes the concatenated current and future latents. The shared video decoder produces RGB-style predictions without modality-specific heads. We  apply the inverse mappings $R_m^{-1}$ to these predictions to recover the corresponding physical quantities or semantic labels, which are visualized in Fig.~\ref{pipe_up}. We optimize the DiT and task modulation using a flow matching objective on future latents, keeping the video VAE and T5 encoder frozen.
\vspace{-0.5em}
\paragraph{Unified Task Modulation.}
Prepending or appending a modality prompt (e.g., ``Predict a depth video.'')   to the language instruction $c$ mixes modality information into the instruction representation, which may make subsequent action learning more difficult. We associate each target modality $m$ with a fixed text prompt and encode it separately using the same frozen T5 encoder. A learnable projector $P_\eta$ maps the resulting text features to a modality embedding $e_m$, which is added to the timestep embedding $e_\tau$, giving $e_{\tau,m}=e_\tau+e_m$.

\subsection{Stage 2. Distilling World Understanding into Action}
\label{sec:stage2}

Stage~1 produces a World Understanding Expert that captures  geometry, semantics, and motion through multimodal predictions. In Stage~2, we aim to transfer this knowledge into an action policy. We approach this transfer through two questions: \emph{where the Action Expert should attend to access relevant world knowledge} and, further, \emph{what information it should extract for action prediction}. In this section, we propose a World-to-Action Distillation (W2AD) strategy that addresses these two questions in sequence, enabling effective knowledge transfer for precise action prediction.

\vspace{-0.5em}
\paragraph{Distillation Framework.}
The action policy uses RGB as its only visual input during deployment. We therefore distill multimodal world knowledge into the policy, turning the questions above into \emph{where to distill from} and \emph{what to distill}.
As shown in Fig.~\ref{pipe_below}, we adopt a Mixture-of-Transformers (MoT) architecture, in which video and action experts interact through joint attention across stacked transformer blocks. We first tune the Action Expert with the frozen World Understanding Expert, then use this expert as the teacher to distill the retrieved knowledge into an RGB student initialized from the same video expert.

\textbf{Where to distill from.}
\label{sec:action_query_tuning}
We first perform \emph{action-query tuning}, coupling the frozen World Understanding Expert $\mathcal{U}_{\Phi}$ with a trainable Action Expert $\mathcal{A}_{\Omega}$ through joint attention. Only $\Omega$ is optimized using video and action losses across all five modalities. Different modalities provide complementary knowledge about the same scene. The video loss updates the Action Expert through joint attention, encouraging it to attend to information needed for multimodal prediction. Training across modalities helps the Action Expert access complementary cues about the same scene. The learned action queries then guide subsequent distillation.

\textbf{What to distill.}
\label{sec:w2ad}
After action-query tuning, we retain $\mathcal{U}_{\Phi}$ as the frozen teacher and copy its weights to initialize the trainable \textbf{World Generation Expert} $\mathcal{G}_{\Psi}$ as an RGB student for distillation. Together with the tuned Action Expert, $\mathcal{G}_{\Psi}$ forms the  policy $\pi_{\Theta}$ through the same MoT architecture. The teacher processes future-video latents from auxiliary modalities $\mathcal{M}_{\mathrm{aux}}=\mathcal{M}\setminus\{\mathrm{rgb}\}$, while the student processes paired RGB latents. Both branches share the current RGB observations, instruction, timestep, and noise.

Let $\mathcal{I}$ denote the set of selected transformer layers. At each $\ell\in\mathcal{I}$, we use the Action Expert's queries $Q_A^\ell$ to retrieve video features from the student and teacher:
\begin{equation}
Z_S^\ell = \operatorname{Attn}(Q_A^\ell,K_S^\ell,V_S^\ell), \qquad
Z_T^\ell = \operatorname{Attn}(\operatorname{sg}(Q_A^\ell),K_T^\ell,V_T^\ell),
\label{eq:action_conditioned_readout}
\end{equation}
where $(K_S^\ell,V_S^\ell)$ and $(K_T^\ell,V_T^\ell)$ are the student and teacher video keys and values, respectively. The stop-gradient operator $\operatorname{sg}$ blocks gradients through the teacher readout, preventing query updates that reduce alignment error by adjusting the teacher target. The queries receive gradients from both the action  loss and the student-side distillation.

As illustrated in the right panel of Fig.~\ref{pipe_below}, we transfer auxiliary-modality information by aligning the normalized teacher and student features:
\begin{equation}
\mathcal{L}_{\mathrm{W2AD}}
=
\mathbb{E}\left[
\frac{1}{|\mathcal{I}|}
\sum_{\ell\in\mathcal{I}}
\left\|
\mathcal{N}(Z_S^\ell)
-
\operatorname{sg}\left(\mathcal{N}(Z_T^\ell)\right)
\right\|_2^2
\right],
\label{eq:w2ad_loss}
\end{equation}
where $\mathcal{N}$ denotes $\ell_2$ normalization, and the squared difference is averaged over action tokens and attention heads.
 This objective supervises the student's visual representations through information selected for action prediction.
\vspace{-0.5em}
\paragraph{Joint Optimization.}
During distillation, we jointly optimize the World Generation Expert and Action Expert while keeping the World Understanding Expert frozen:
\begin{equation}
\mathcal{L}_{\mathrm{S2}}
=
\mathcal{L}_{\mathrm{act}}
+
\lambda_{\mathrm{rgb}}\mathcal{L}_{\mathrm{RGB}}
+
\lambda_{\mathrm{dist}}\mathcal{L}_{\mathrm{W2AD}},
\label{eq:distillation_objective}
\end{equation}
where $\mathcal{L}_{\mathrm{act}}$ and $\mathcal{L}_{\mathrm{RGB}}$ are the action and RGB video flow matching losses, respectively, and $\lambda_{\mathrm{rgb}}$ and $\lambda_{\mathrm{dist}}$ weight the video and distillation losses.

%% file: sections/4-Experiments.tex
\section{Experiment}

\vspace{-0.5em}
\subsection{Experimental Setup}

\vspace{-0.5em}
\textbf{Implementation Details.}
Our model is built on Wan2.2-TI2V-5B~\citep{wan2025wan} and trained on $120 \times \mathrm{H200}$ GPUs. We use a learning rate of $5\times10^{-5}$ for both Stage~1 training and the Stage~2 Action Expert, and $1\times10^{-5}$ for the RGB student video expert during distillation. We use the AdamW~\citep{loshchilov2017decoupled} optimizer with $\beta_1=0.9$, $\beta_2=0.95$, and a weight decay of $0.01$. At inference time, we deploy only the RGB student and Action Expert, with RGB observations as the only visual input.

\textbf{Datasets and Platforms.}
We curate approximately $600{,}000$ multimodal video clips totaling $1{,}200$ hours, covering simulated and real-world manipulation and human--object interaction. We generated missing annotations using Qwen2-VL~\citep{wang2024qwen2} for task descriptions, DPFlow~\citep{morimitsu2025dpflow} for optical flow, MoGe-2~\citep{wang2026moge} for depth and normals, and LangSAM~\citep{liu2024grounding, ravi2025sam} for segmentation. We train and evaluate policies on three platforms, as described below.

\textit{RoboTwin~\citep{chen2025robotwin}.}
We replay official training trajectories to obtain synchronized multimodal data. We jointly train on $27{,}500$ trajectories across $50$ tasks from the Clean and Random configurations and evaluate under both settings.

\textit{DexJoCo~\citep{wang2026dexjoco}.}
We similarly replay $1{,}100$ official demonstrations spanning six single-arm and five bimanual tasks, following the official multi-task training setting.

\textit{Real-World Robot.}
We conduct real-world experiments on a Galaxea R1 Lite robot~\citep{jiang2025galaxea} using three tasks for qualitative demonstrations and five additional tasks for quantitative evaluation. The latter include Bottle to Bin, Tissue to Drawer, Transfer Milk, Stack Ladles, and Cup to Coaster.
For these five tasks, we collect 30 demonstrations per task and train a separate \krug{} policy for each.

\begin{figure}[t]
\centering
\includegraphics[width=\linewidth]{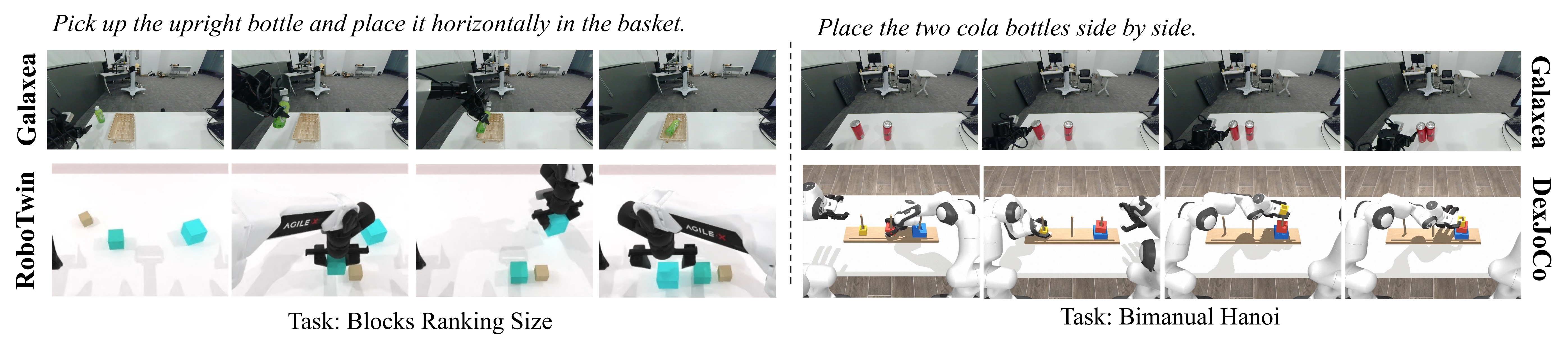}
\vspace{-1.5em}
\caption{\textbf{Qualitative results of \krug{}.} We present rollouts on the real-world Galaxea R1 Lite robot, DexJoCo, and RoboTwin.}
\label{demo}
\end{figure}

\begin{table*}[t]
\centering
\caption{Evaluation on RoboTwin 2.0 simulation tasks under clean and randomized settings.}
\label{tab:robotwin-evaluation}
\small
\renewcommand{\arraystretch}{0.8}

\resizebox{\textwidth}{!}{%
\begin{tabular}{l*{10}{c}}
\toprule
\multirow{2}{*}{\textbf{Simulation Task}}
& \multicolumn{2}{c}{\textbf{$\pi_{0.5}$}}
& \multicolumn{2}{c}{\textbf{X-VLA}}
& \multicolumn{2}{c}{\textbf{Motus}}
& \multicolumn{2}{c}{\textbf{LingBot-VA}}
& \multicolumn{2}{c}{\textbf{Ours}} \\
\cmidrule(lr){2-3}
\cmidrule(lr){4-5}
\cmidrule(lr){6-7}
\cmidrule(lr){8-9}
\cmidrule(lr){10-11}
& Clean & Rand.
& Clean & Rand.
& Clean & Rand.
& Clean & Rand.
& Clean & Rand. \\
\midrule

\textit{adjust\_bottle}
& \textbf{100} & \textbf{99}
& \textbf{100} & \textbf{99}
& 89 & 93
& 90 & 94
& 98 & \textbf{99} \\

\textit{$\ldots$ (50 tasks)}
& & & & & & & & & & \\

\textit{place fan}
& 87 & 85
& 80 & 75
& 91 & 87
& \textbf{99} & 93
& \textbf{99} & \textbf{97} \\

\textit{stamp seal}
& 79 & 55
& 76 & 82
& 93 & 92
& 96 & 97
& \textbf{100} & \textbf{98} \\

\midrule
\textbf{\textit{Average (\%)}}
& 82.74 & 76.76
& 72.80 & 72.84
& 88.66 & 87.02
& \textbf{92.90} & 91.50
& 92.76 & \textbf{91.82} \\
\bottomrule
\end{tabular}%
}
\end{table*}

\begin{table*}[t]
\centering
\caption{
\textbf{Multi-task performance on DexJoCo.}
Success rates (\%) under the \textit{rand-obj} configuration. The suffix /B denotes bimanual tasks.
 DECO results are from its official release.
DP-T and $\pi_{0.5}$ results are quoted from DexJoCo v1. DP-T's reported average is 33.2\% (mean of displayed values: 28.2\%). Bold marks the best result in each row.
}
\label{tab:multitask_performance}
\small
\renewcommand{\arraystretch}{0.55}
\setlength{\tabcolsep}{5pt}
\begin{tabularx}{0.6\linewidth}{
    @{}l *{4}{>{\centering\arraybackslash}X}@{}
}
\toprule
Task & DP-T & $\pi_{0.5}$ & DECO & Ours \\
\midrule
Hammer Nail  & 58.7 & \textbf{86.7} & 68.0 & 80.0 \\
Click Mouse  & 38.7 & 80.7 & \textbf{90.0} & 80.0 \\
Pick Bucket  & 55.3 & 83.3 & 80.0 & \textbf{90.0} \\
Pinch Tongs  & 6.0  & 45.3 & 46.0 & \textbf{76.0} \\
Fold Glasses & 11.3 & 42.0 & 50.0 & \textbf{72.0} \\
Water Plant  & 60.0 & 84.0 & \textbf{88.0} & 76.0 \\
\midrule
Unlock iPad/B & 0.0  & 0.7  & 40.0 & \textbf{42.0} \\
Hanoi/B       & 8.0  & 6.0  & 18.0 & \textbf{22.0} \\
Assembly/B    & 1.3  & 3.3  & 0.0  & \textbf{8.0} \\
Microwave/B   & 42.7 & 39.3 & 64.0 & \textbf{78.0} \\
Photograph/B  & 28.0 & 29.3 & \textbf{76.0} & 40.0 \\
\midrule
Avg. & 33.2 & 45.5 & 56.4 & \textbf{60.4} \\
\bottomrule
\end{tabularx}
\end{table*}

\begin{table*}[t]
\centering

\captionsetup{
    justification=raggedright,
    singlelinecheck=false,
    skip=7pt
}

\begin{minipage}[t]{0.48\textwidth}
\centering

\caption{Generalization to real-world manipulation.
Success rates (\%) over ten trials per real-robot task.
Bold indicates the best.}
\label{robot-success-left}

\small
\renewcommand{\arraystretch}{1.1}
\setlength{\tabcolsep}{3pt}

\begin{tabular*}{\linewidth}{
    @{\extracolsep{\fill}}lccc@{}
}
\toprule
\shortstack{\textbf{Task}\\\strut}
& \shortstack{\textbf{VPP}\\\strut}
& \shortstack{$\boldsymbol{\pi}_{0.5}$\\\strut}
& \shortstack{\krug{}\\\strut} \\
\midrule
Bottle to Bin    & 40 & 50 & \textbf{80} \\
Tissue to Drawer & 40 & 30 & \textbf{70} \\
Transfer Milk    & 60 & 70 & \textbf{90} \\
Stack Ladles     & 30 & 20 & \textbf{60} \\
Cup to Coaster   & 60 & 40 & \textbf{80} \\
\midrule
Average          & 46 & 42 & \textbf{76} \\
\bottomrule
\end{tabular*}
\end{minipage}%
\hfill
\begin{minipage}[t]{0.48\textwidth}
\centering

\caption{Ablation study of Stage~1 pretraining on real-world tasks. 
Success rates (\%) over ten trials per real-robot task.
Bold indicates the best.}
\label{robot-success-right}

\small
\renewcommand{\arraystretch}{1.1}
\setlength{\tabcolsep}{3pt}

\begin{tabular*}{\linewidth}{
    @{\extracolsep{\fill}}lccc@{}
}
\toprule
\shortstack{\textbf{Task}\\\strut}
& \shortstack{%
    {\scriptsize\textbf{w/o}}\\
    {\scriptsize\textbf{Stage~1}}}
& \shortstack{%
    {\scriptsize\textbf{RGB-only}}\\
    {\scriptsize\textbf{Stage~1}}}
& \shortstack{\krug{}\\\strut} \\
\midrule
Bottle to Bin    & 40 & 70 & \textbf{80} \\
Tissue to Drawer & 50 & 60 & \textbf{70} \\
Transfer Milk    & 60 & 70 & \textbf{90} \\
Stack Ladles     & 20 & 40 & \textbf{60} \\
Cup to Coaster   & 50 & 60 & \textbf{80} \\
\midrule
Average          & 44 & 60 & \textbf{76} \\
\bottomrule
\end{tabular*}
\end{minipage}

\end{table*}

\begin{table}[t]
\centering
\normalsize
\renewcommand{\arraystretch}{1.05}
\setlength{\tabcolsep}{2pt}
\caption{World understanding on RoboTwin and DexJoCo.
\emph{Unaligned} uses the predicted depth without per-frame rescaling.
\emph{Median-aligned} rescales each predicted depth map to match the median
ground-truth depth of that frame. Bold indicates the best result in each
column. A dash indicates an unsupported modality.}
\label{multi-dingliang}
\begin{tabular*}{0.94\linewidth}{@{\extracolsep{\fill}}l*{8}{c}@{}}
\toprule
& \multicolumn{2}{c}{\textbf{Surface normals}}
& \multicolumn{4}{c}{\textbf{Depth} (AbsRel $\downarrow$)}
& \multicolumn{2}{c}{\textbf{Segmentation}} \\
\cmidrule(lr){4-7}
& \multicolumn{2}{c}{mAE $\downarrow$}
& \multicolumn{2}{c}{Unaligned}
& \multicolumn{2}{c}{Median-aligned}
& \multicolumn{2}{c}{mIoU $\uparrow$} \\
\cmidrule(lr){2-3}\cmidrule(lr){4-5}\cmidrule(lr){6-7}\cmidrule(lr){8-9}
\textbf{Method}
& RoboTwin & DexJoCo & RoboTwin & DexJoCo
& RoboTwin & DexJoCo & RoboTwin & DexJoCo \\
\midrule
MoGe-2
& \textbf{10.29} & \textbf{12.94}
& 2.32 & 0.97
& 0.11 & \textbf{0.30}
& -- & -- \\
VGGT-$\Omega$
& -- & --
& 2.03 & 1.50
& \textbf{0.08} & 0.31
& -- & -- \\
LangSAM
& -- & --
& -- & --
& -- & --
& 0.79 & \textbf{0.83} \\
Ours
& 13.15 & 16.02
& \textbf{0.30} & \textbf{0.59}
& 0.10 & 0.34
& \textbf{0.93} & 0.81 \\
\bottomrule
\end{tabular*}
\end{table}

\begin{figure}[t]
\centering
\includegraphics[width=\linewidth]{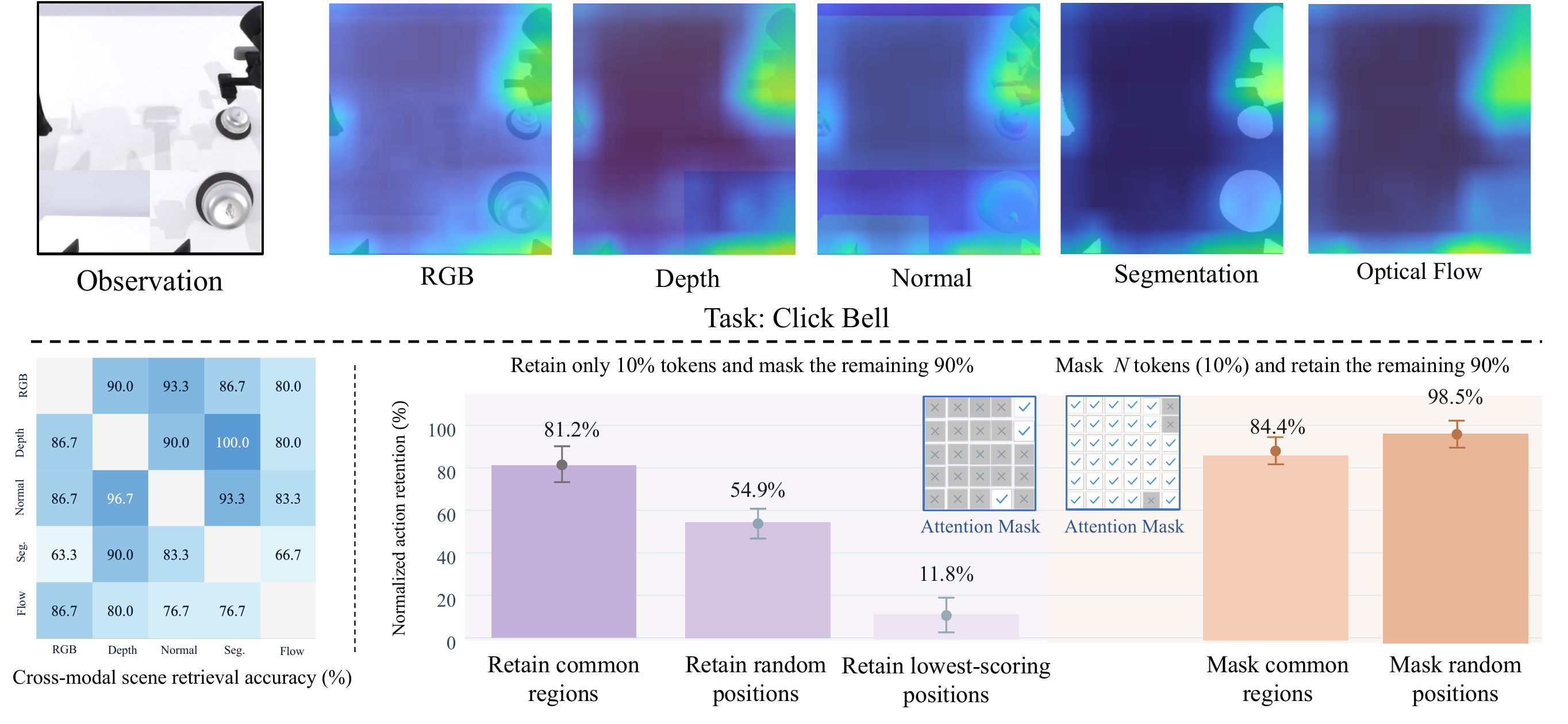}
\caption{Cross-modal attention maps (top), scene retrieval accuracy (bottom left), and normalized action retention (bottom right). Both quantitative evaluations cover six tasks with five scenes per task.}
\label{huanxing}
\end{figure}

\vspace{-0.5em}
\subsection{Evaluation in Simulation}
In this section, we evaluate \krug{} through quantitative comparisons and qualitative rollouts on RoboTwin and DexJoCo. As shown in Table~\ref{tab:robotwin-evaluation}, \krug{} achieves success rates of $92.76\%$ and $91.82\%$ on RoboTwin~2.0 under the Clean and Random settings, respectively, performing comparably to LingBot-VA~\citep{li2026causal} on Clean and achieving the best average performance on Random. \krug{} also substantially outperforms X-VLA~\citep{zheng2026x} under both settings. As shown in Table~\ref{tab:multitask_performance}, \krug{} achieves an average success rate of $60.4\%$ on DexJoCo, outperforming DECO~\citep{li2026deco} ($56.4\%$) and $\pi_{0.5}$~\citep{pi05} ($45.5\%$), and ranks first on $7$ of $11$ tasks. Fig.~\ref{demo} presents qualitative rollouts on both simulation benchmarks, illustrating successful task execution.

\subsection{Real-World Post-Training}
Given the difficulty of collecting high-quality multimodal data on real robots, we support post-training without auxiliary multimodal data. Using RGB observations, robot states, instructions, and actions, we jointly train the pretrained World Understanding Expert from Stage~1 and an Action Expert with $\mathcal{L}_{\mathrm{post}}^{\mathrm{RGB}}=\mathcal{L}_{\mathrm{RGB}}+\mathcal{L}_{\mathrm{act}}$. Through joint attention, the Action Expert uses pretrained world knowledge for action prediction. Successful rollouts are shown in Fig.~\ref{demo}. We further conduct quantitative
evaluation on the five tasks under the same RGB post-training protocol. As shown in Table~\ref{robot-success-left}, our
policy achieves an average success rate of 76\%, compared with 46\% for VPP~\citep{vpp} and 42\% for $\pi_{0.5}$~\citep{pi05}.

To assess the contributions of additional pretraining data and multimodal world knowledge to real-world performance,
we compare \krug{} with two baselines trained without Stage 1 and with RGB-only Stage 1, respectively, as shown in Table~\ref{robot-success-right}.
RGB-only Stage 1 improves the average success rate by 16  percentage points over training without Stage 1, supporting the benefit of additional embodied-data pretraining. \krug{} further improves the average success rate by  16 percentage points  over RGB-only Stage 1, suggesting that multimodal pretraining provides representations that better support real-world control.

\subsection{World Understanding Evaluation}
We evaluate the Stage~1 World Understanding Expert's depth, surface-normal, and segmentation predictions on RoboTwin and DexJoCo using simulator-provided ground truth. We exclude optical flow because its supervision uses DPFlow~\citep{morimitsu2025dpflow} estimates. For each dataset, we sample $100$ observations at time $t$. Given an observation at $t$, \krug{} predicts the corresponding modalities at $t+1$, while the baselines estimate them directly from the ground-truth RGB frame at $t+1$. We report mean angular error (mAE) for surface normals and mean intersection over union (mIoU) over the foreground and background classes for segmentation.
For predicted depth \(\hat d\) and ground truth \(d\), absolute relative error (AbsRel) averages \(|\hat d-d|/d\) over valid pixels. To account for scale ambiguity, we supplement the  unaligned AbsRel scores with results after per-frame median alignment for all depth predictors.

As shown in Table~\ref{multi-dingliang}, \krug{} achieves
lower unaligned AbsRel than VGGT-$\Omega$~\citep{wang2026vggt}
and MoGe-2~\citep{wang2026moge} on both datasets. After per-frame median alignment, KRUG achieves AbsRel scores of 0.10 and 0.34 on RoboTwin and DexJoCo, respectively, compared with the best results of 0.08 and 0.30 obtained by specialized perception models. Compared with LangSAM~\citep{liu2024grounding,ravi2025sam}, \krug{} achieves higher segmentation mIoU on RoboTwin and slightly lower mIoU on DexJoCo. MoGe-2 achieves the lowest surface-normal error on both datasets. Notably, KRUG predicts future modalities from the current RGB frame, whereas specialized models directly observe the target frame.

\vspace{-0.5em}
\subsection{Common Attention Regions}

\textbf{Visualization of Common Attention Regions.}
Different modalities of the same scene encode shared physical information.  
We therefore examine whether the Action Expert attends to similar locations across modalities. After action-query tuning, we identify common attention regions based on action-token attention to future-video positions across all five modalities. The top row of Fig.~\ref{huanxing} shows similar high-attention regions across all five modalities.
 Attention maps are overlaid on the model's direct RGB-style predictions for each modality.
We refer to regions that receive high attention across modalities   as \emph{common attention regions}.
To further assess cross-modal consistency, we report cross-modal scene retrieval accuracy in the bottom-left matrix of Fig. 5. Each entry measures how often the corresponding scene is correctly identified across modalities among five candidates from the same task. These results suggest that the Action Expert captures consistent, scene-specific information across modalities.

\textbf{Importance of Common Attention Regions.}
After distillation, we retain or mask the top $10\%$ of positions by shared attention score in the RGB student's action-to-video attention. We define normalized action retention as $1-E/E_{\mathrm{block}}$, where $E$ denotes the action RMSE relative to the full model and $E_{\mathrm{block}}$ denotes the corresponding RMSE when all future-video tokens are blocked.  Retaining these positions yields $81.2\%$ retention, compared with $54.9\%$ and $11.8\%$ for equally sized randomly selected and lowest-scoring sets, respectively. Masking them yields $84.4\%$, compared with $98.5\%$ when masking an equal number of random positions. These results support the relevance of common attention regions to the final RGB action policy.

\subsection{Ablation Study}

\begin{table}[t]
\centering
\caption{Ablation study of different training components on RoboTwin~2.0.
Success rates are reported under the Clean and Random settings. $\dagger$ denotes RGB-only action-query tuning
and RGB-to-RGB distillation.}
\label{tab:ablation-stage}
\vspace{10pt}
\normalsize
\renewcommand{\arraystretch}{1}
\setlength{\tabcolsep}{5pt}

\begin{tabular*}{0.8\linewidth}{@{\extracolsep{\fill}}cccccc@{}}
\toprule
\multirow{2}{*}{\textbf{ID}}
& \multirow{2}{*}{\textbf{Stage 1}}
& \multirow{2}{*}{%
    \shortstack{\textbf{Action-Query}\\\textbf{Tuning}}}
& \multirow{2}{*}{\textbf{Distillation}}
& \multicolumn{2}{c}{\textbf{Success Rate (\%)} $\uparrow$} \\
\cmidrule(lr){5-6}
& & & & \textbf{Clean} & \textbf{Random} \\
\midrule
1 & \xmark & \cmark & \cmark & 76.35 & 74.31 \\
2 & \xmark & \xmark & \xmark & 83.74 & 82.90 \\
3 & Multimodal & \xmark & \cmark & 85.62 & 84.58 \\
4 & Multimodal & \cmark & \xmark & 87.23 & 86.48 \\
\midrule
5 & RGB-only & \cmark\textsuperscript{$\dagger$}
& \cmark\textsuperscript{$\dagger$}
&  88.07 & 87.19 \\
6 & Multimodal & \cmark & \cmark & \textbf{92.76} & \textbf{91.82} 
\\
\bottomrule
\end{tabular*}
\par
\end{table}

We further conduct ablations on multimodal instruction tuning, action-query tuning,  distillation, and RGB-only training  on RoboTwin~2.0. As shown in Table~\ref{tab:ablation-stage}, the full model (ID~6) achieves the highest success rates of $92.76\%$ and $91.82\%$ under  Clean and Random, respectively. ID~2 jointly trains the original video generator and an Action Expert using  RGB video and action losses.

\textbf{Multimodal Instruction Tuning.}
ID~1 skips Stage~1 and tunes the Action Expert with the frozen original video generator on multimodal targets before distillation. Its success rates drop to $76.35\%$ and $74.31\%$, below those of ID~2. Without prior multimodal adaptation, the frozen generator has not learned to express world knowledge through auxiliary modalities. Updating only the Action Expert may therefore be insufficient to identify useful world information and may even encourage attention to regions irrelevant to action prediction.

\textbf{Action-Query Tuning.}
Skipping action-query tuning (ID~3) reduces the success rates to $85.62\%$ and $84.58\%$. This step trains the Action Expert to attend to useful regions across RGB and auxiliary modalities. The learned queries then guide feature retrieval from the RGB student and multimodal teacher during distillation. Without this step, alignment may focus on less relevant information. The larger drop compared with ID~4 highlights the importance of learning where to attend in this setting.

\textbf{Distillation.}
After action-query tuning, we jointly train the RGB student and Action Expert without distillation (ID~4), achieving success rates of  $87.23\%$ and $86.48\%$. Explicit multimodal alignment provides further gains by transferring the teacher's world understanding into the visual features used for action prediction. These results suggest that learning where to attend and what information to extract are complementary for action prediction.

\textbf{RGB-only Training.}
To evaluate the value of
auxiliary-modality supervision for action prediction, ID 5 uses an entirely RGB-only pipeline, including Stage 1,  action-query tuning, and RGB-to-RGB distillation. During Stage 1, ID 5 and ID 6  are trained on equal amounts of RGB and multimodal data, respectively. Even with RGB alone, the training pipeline (ID 5) outperforms joint training (ID 2) by more than four percentage points in both settings. The multimodal pipeline outperforms this RGB-only pipeline by 4.69 and 4.63 percentage points on Clean and Random (ID 5 vs. ID 6).

%% file: sections/5-Conclusion.tex
\section{Conclusion}
\vspace{-0.5em}
Video generators encode implicit world knowledge, yet high-fidelity video predictions alone do not ensure precise robot control. \krug{} makes this knowledge explicit by adapting a pretrained video generator into a World Understanding Expert through multimodal instruction tuning. World-to-Action Distillation then transfers action-relevant knowledge into an RGB-based policy by learning \textit{where to distill from} and \textit{what to distill}. Experiments on RoboTwin, DexJoCo, and real-world manipulation tasks demonstrate the effectiveness of \krug{}, highlighting the value of explicit world understanding for action prediction.